\documentclass[letterpaper, 10 pt, journal, twoside]{ieeetran}

\IEEEoverridecommandlockouts

\title{\LARGE \bf
Efficient Online Robotic Reinforcement Learning with \\
Explicit Manifold Alignment
}

\author{Wenkai Guo$^{1}$, Peizhi Tang$^{1}$, Yukun Bai$^{1}$, Ziming Yan$^{1}$, Haoyuan Deng$^{1}$, Guanxing Lu$^{2}$, Shijie Li$^{3}$, and Ziwei~Wang$^{1\dagger}$
\thanks{Manuscript received: March 1, 2026; Revised: May 24, 2026; Accepted: June 18, 2026.}% Use only for final RAL version; replace placeholders with the dates from the RA-L final-submission email.
\thanks{This paper was recommended for publication by Editor Jens Kober upon evaluation of the Associate Editor and Reviewers' comments.
This work was supported by MoE AcRF Tier 2 (MOE-T2EP50125-0004), Singapore National Robotics Programme Research Project DS-RFM M25N4N2009 and DEM M25N4N2150, MoE Tier 1 Seed Project RS17/24, and Industrial Next.}
\thanks{$^{1}$ School of Electrical and Electronic Engineering, Nanyang Technological University, Singapore}
\thanks{$^{2}$ Shenzhen International Graduate School, Tsinghua University, China}
\thanks{$^{3}$ Institute for Infocomm Research, A*STAR, Singapore}
\thanks{$^{\dagger}$Corresponding author: \textit{ziwei.wang@ntu.edu.sg}}
\thanks{Digital Object Identifier (DOI): see top of this page.}}

\usepackage[T1]{fontenc}
\usepackage[utf8]{inputenc}
\usepackage{graphicx}
\usepackage{epsfig}
\usepackage{amsmath}
\usepackage{amssymb}
\usepackage{amsthm}
\usepackage{algorithm}
\usepackage{algorithmic}
\usepackage{booktabs}
\usepackage{multirow}
\usepackage{enumitem}
\usepackage{array}
\usepackage{bm}
\usepackage{xcolor}
\usepackage{wrapfig}
\usepackage{cite}
\usepackage{url}
\usepackage{hyperref}
\usepackage{cleveref}

\newtheorem{theorem}{Theorem}

\newtheorem{proposition}{Proposition}

\newcommand{\ie}{\textit{i.e.}}
\newcommand{\eg}{\textit{e.g.}}

\newcommand{\EE}{\mathbb{E}}
\newcommand{\RR}{\mathbb{R}}

\newcommand{\cS}{\mathcal{S}}
\newcommand{\cA}{\mathcal{A}}

\newcommand{\cM}{\mathcal{M}}

\definecolor{REMAblue}{RGB}{31,119,180}
\definecolor{REMAgreen}{RGB}{44,160,44}
\definecolor{REMAred}{RGB}{214,39,40}
\definecolor{ChangeColor}{RGB}{0,0,160}
\DeclareRobustCommand{\rev}[1]{{#1}}

\begin{document}

\maketitle
\markboth{IEEE Robotics and Automation Letters. Preprint Version. Accepted June, 2026}
{Guo \MakeLowercase{\textit{et al.}}: Efficient Online Robotic Reinforcement Learning with Explicit Manifold Alignment}

\begin{abstract}

Online reinforcement learning (RL) enables robots to continuously improve through real-world interaction, yet achieving high success rates in contact-rich manipulation remains challenging due to sparse binary rewards. \rev{Conventional reward-shaping methods rely on hand-designed goal-proximity heuristics and seldom differentiate informative near-success failures from uninformative divergent trials, leading to inefficient exploration and potential reward hacking.} By contrast, we propose Reinforcement Learning with Explicit Manifold Alignment (REMA) to refine credit assignment by penalizing uninformative deviations while preserving informative trials. Specifically, \rev{given a small set of successful demonstrations,} we formulate that trajectory informativeness can be quantified based on the deviation from the manifold of successful behaviors, where exploring off-manifold state space introduces task-irrelevant noise into value estimates. We first construct a reference manifold via spectral compression of successful trajectories, where low-frequency components encode task-relevant motion patterns and serve as a proxy for informativeness. During online learning, the informativeness of failed trajectories is assessed via normalized spectral distance to the manifold, with distant trajectories receiving penalties to suppress their influence on value learning. Experiments show that REMA \rev{outperforms the evaluated baselines on the studied simulation and real-world tasks}. In human-in-the-loop real-robot RL, it \rev{lowers intervention from 60.8\% to 29.9\% and improves autonomous success from 62.5\% to 80.6\%. Project website: \url{https://wkguo.github.io/REMA/}.}
\end{abstract}


\section{Introduction}

\IEEEPARstart{D}{eep} reinforcement learning (RL) enables agents to master complex robotic behaviors through trial-and-error interactions~\cite{gu2017deep,kumar2023pretrainingrobotsofflinerl}. Recent value-based RL advances further guide robotic manipulation through learned value estimates~\cite{haarnoja2018soft,radosavovic2024real}. However, achieving high performance in contact-rich manipulation remains challenging due to sparse binary rewards, which provide minimal feedback for distinguishing productive exploration from uninformative attempts~\cite{vecerik2017leveraging}.

To address reward sparsity, conventional reward-shaping methods introduce auxiliary dense rewards from manually designed heuristics. These methods compute intermediate rewards from engineered features such as target distance or subgoal progress~\cite{yu2020meta,mezghani2023learning,guo2025vla}, providing more frequent feedback than sparse learning signals~\cite{cheng2021heuristic,devidze2022exploration}. However, a fundamental limitation persists: these approaches assign credit primarily based on goal proximity, \rev{and typically do not explicitly differentiate among failures that miss the terminal condition.} This overlooks the distinction between \textit{informative failures} following task-relevant motion and \textit{uninformative failures} in irrelevant regions, reducing exploration efficiency and risking reward hacking~\cite{skalse2022defining}.

\begin{figure}[t] 
\centering 
\includegraphics[width=0.95\columnwidth]{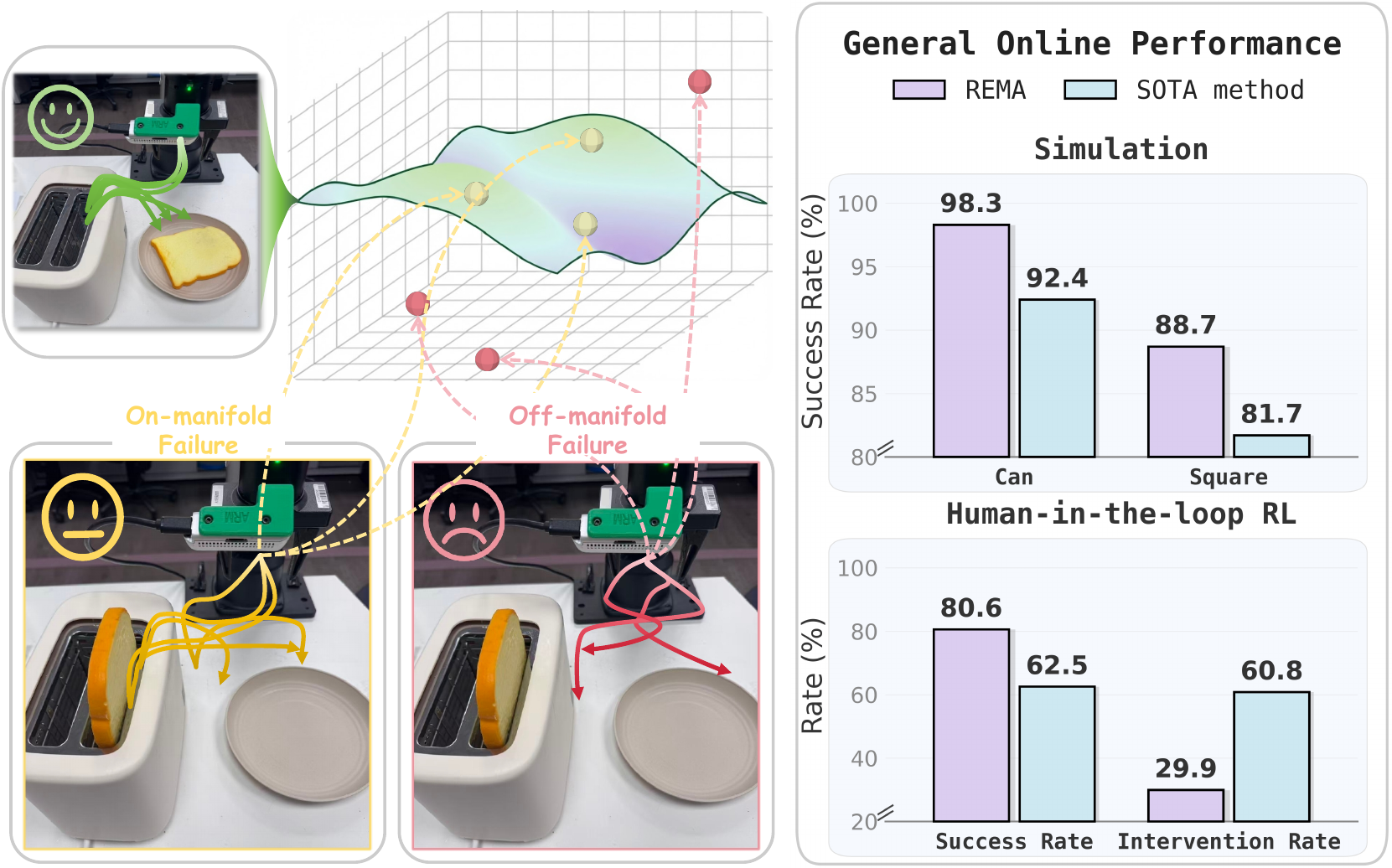}
\caption{REMA penalizes failures distant from the reference manifold derived from successful trajectories, refining credit assignment for value learning.}
\label{fig:teaser} 
\end{figure}

We propose REMA, \rev{a demonstration-aided online RL framework} that assigns credit based on trajectory informativeness rather than goal proximity, enabling discriminative value learning under sparse rewards. Drawing on the spectral concentration property that smooth signals are well-approximated by their low-frequency components, we define informativeness as geometric alignment with the manifold of successful behaviors. REMA constructs this reference manifold from successful demonstrations via spectral compression with the Discrete Cosine Transform (DCT), which isolates low-frequency motion patterns as a proxy for informativeness while filtering task-irrelevant execution noise. During online learning, each trajectory is evaluated by normalized spectral distance to this manifold; distant trajectories incur penalties that suppress their influence on value estimation, whereas informative trials are preserved to guide policy learning (\Cref{fig:teaser}). This plug-in mechanism improves exploration efficiency without modifying the underlying RL algorithm. \rev{Experiments show that REMA achieves 1.2$\times$ faster convergence and 7.4\% higher success rates in simulation; in real-world human-in-the-loop RL, it lowers intervention from 60.8\% to 29.9\% and improves success from 62.5\% to 80.6\%.}

Our main contributions are: \begin{itemize} \item We propose REMA, a geometry-aware credit assignment method that penalizes uninformative deviations while preserving informative trials. \item We introduce a spectral reference manifold that evaluates trajectory informativeness through normalized distances. \item \rev{We show on the evaluated simulation and real-world tasks that REMA achieves faster convergence, higher success rates, and lower intervention than baselines.} \end{itemize}

\section{Related Work}
\label{sec:related}

\subsection{Online RL for Robotic Manipulation}

Online RL improves policies through real-world interaction and commonly follows two paradigms: learning from scratch and offline-to-online fine-tuning. The first learns policies through online exploration~\cite{ball2023efficient,chebotar2023q,lu2025human,deng2026e2hil}, but in contact-rich manipulation with sparse rewards, this suffers from prohibitive sample inefficiency as stochastic exploration struggles to discover high-reward states without prior guidance~\cite{vecerik2017leveraging, dong2025reinforcement}. The second leverages offline pretrained policies followed by online fine-tuning~\cite{nakamoto2023cal,zhou2024efficient,lu2025human}, initializing within high-return regions. However, once agents explore beyond the pretrained distribution, sparse rewards provide weak credit assignment. Based on this consideration, existing methods rarely separate useful structural variation from irrelevant execution noise.

\subsection{Manifold Learning for Robotic Policy Optimization}

Manifold learning has been employed in robotics to capture the intrinsic structure of high-dimensional state spaces. Prior works learn low-dimensional structures for policy optimization via auxiliary modules~\cite{jin2025soe} or trajectory constraints~\cite{liu2022robot}. \rev{Related works~\cite{lee2023emmp,lee2024mmppp,lee2025mmfp} learn motion manifold primitives for trajectory generation from demonstrations, sharing the manifold abstraction with REMA but targeting generative modeling rather than RL scenarios.}
Most of these methods require modifying the actor objective or training latent models. \rev{SOE~\cite{jin2025soe} reshapes exploration in a learned latent action space, whereas REMA performs trajectory-space reward calibration after rollouts are collected; the two mechanisms act at different stages and are conceptually complementary.}
In contrast, REMA constructs an explicit task manifold in the robot's end-effector space using spectral compression and deploys it as a fixed geometric reference on top of standard value-based RL algorithms.

\subsection{Reward Shaping and Outcome-Driven Exploration}

Reward shaping addresses sparse rewards by providing intermediate feedback. Conventional approaches often rely on manually designed heuristics, such as Euclidean distance to goals or subgoals~\cite{devidze2022exploration,ng1999policy,nair2018overcoming}. While denser, they \rev{typically do not explicitly model the \textit{structural quality} of trajectories, and can assign similar credit to} informative near-misses and divergent failures based solely on state proximity. Recent learning-based methods~\cite{pathak2017curiosity,ma2024highly} automate reward design but often focus on novelty rather than task-specific informativeness. Hindsight Experience Replay (HER)~\cite{andrychowicz2017hindsight} relabels failed trajectories as successes for alternative goals, but modifies the learning objective and can risk reward hacking toward easier surrogate goals~\cite{skalse2022defining}.

\section{Problem Formulation}
\label{sec:problem}

We formulate the robotic manipulation task as an infinite-horizon Markov Decision Process (MDP) with episodic resets, defined by the tuple $\cM = (\cS, \cA, P, R, \gamma)$. Here, $\cS$ denotes the state space, $\cA \subset \RR^d$ is the continuous action space, $P: \cS \times \cA \to \Delta(\cS)$ represents the transition dynamics, \rev{$\Delta(\cS)$ denotes the set of probability distributions over $\cS$,} $R: \cS \times \cA \to \RR$ is the reward function, and $\gamma \in [0, 1)$ is the discount factor.

\textbf{Sparse Reward Setting.}
We consider tasks with binary sparse rewards, provided only upon successful completion:
\begin{equation}
    R(s,a) = \mathbf{1}[\text{task completed}].
\end{equation}
This matches real-world settings where dense rewards for contact-rich manipulation are tedious to design and prone to reward hacking.

\textbf{Objective and Value Estimation.}
The agent learns a policy $\pi: \cS \to \Delta(\cA)$ that maximizes the expected cumulative return $J(\pi) = \EE_{\pi}\left[\sum_{t=0}^{\infty} \gamma^t R(s_t, a_t)\right]$. Value-based methods estimate the state-action value function
\begin{equation}
    Q^\pi(s,a) = \EE_\pi\left[\sum_{t=0}^{\infty} \gamma^t R(s_t, a_t) \mid s_0 = s, a_0 = a\right]
\end{equation}
and optimize $\pi$ by selecting actions that maximize $Q^\pi(s,a)$.

\begin{figure}[t]
    \centering
    \includegraphics[width=0.48\textwidth]{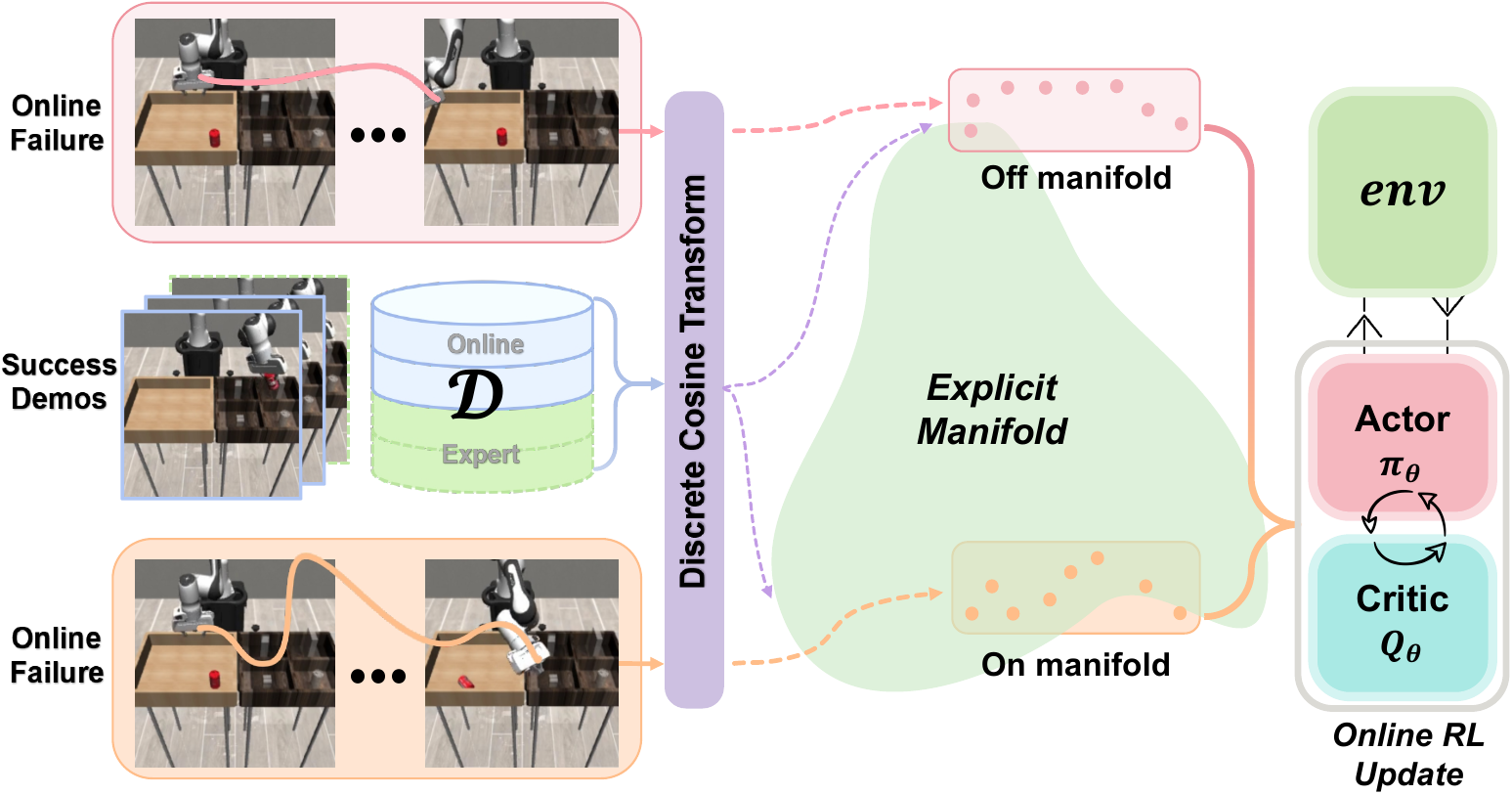}
    \caption{Method overview. REMA constructs a spectral manifold from successful trajectories (demonstrations or online successes), evaluates each online failure by its distance to this manifold, and calibrates rewards based on the alignment score.}
    \label{fig:pipeline}
    \vspace{-1em}
\end{figure}

\textbf{The Sparse-Reward Dilemma.}
Sparse rewards present a dilemma for value learning: the agent needs failed trajectories to avoid overestimation of Q-values, yet indiscriminate inclusion of all failures introduces noise from irrelevant rollouts that degrades the very estimates they should have. Consider a pick-and-place task: a trajectory that narrowly misses grasping the object encodes task-relevant spatial structure, whereas one wandering in free space provides negligible task information. \rev{Under sparse rewards and a limited online budget, standard value learning struggles to reliably differentiate the two cases, leaving the geometric similarity of near-success failures to successful trajectories unrecognized.} Addressing this requires assessing trajectory quality relative to known successful behaviors. \Cref{fig:pipeline} illustrates the pipeline: REMA constructs a reference manifold from successful trajectories, evaluates online trajectories against it, and \rev{calibrates rewards by post-processing} based on the resulting alignment.

\section{REMA}
\label{sec:method}

REMA refines credit assignment through explicit manifold alignment. We formalize trajectory informativeness and validate its impact on value learning (\Cref{sec:informativeness}), describe manifold construction via SE(3)-aware alignment and spectral compression (\Cref{sec:spectral_manifold}), and present the credit assignment mechanism (\Cref{sec:calibration}).

\subsection{Trajectory Informativeness and Spectral Manifold}
\label{sec:informativeness}

\textbf{Geometric Trajectories and Spectral Characterization.}
While the policy operates on the full state $s \in \cS$, task progress in manipulation is primarily governed by end-effector motion. We define a projection $\phi: \cS \to \RR^D$ that extracts the task-space configuration $\mathbf{x}_t = \phi(s_t) = [\mathbf{p}_t, \mathbf{r}_t, \mathbf{g}_t]$, where $\mathbf{p}_t \in \RR^3$ denotes translation, $\mathbf{r}_t$ rotation (\eg, quaternion), and $\mathbf{g}_t$ gripper state. An RL episode thus induces a geometric trajectory $\tau = (\mathbf{x}_0, \ldots, \mathbf{x}_T) \in \RR^{T \times D}$. We posit that successful trajectories concentrate near a low-dimensional manifold $\cM_{\text{ref}}$ in this space, and that a trajectory's informativeness can be quantified by its proximity to $\cM_{\text{ref}}$.

Measuring this proximity directly is complicated by execution-speed variability and high-dimensional raw trajectories. Smooth, task-directed motions concentrate energy in low-frequency spectral components, while erratic behaviors produce dispersed high-frequency content. After geometric alignment (\Cref{sec:spectral_manifold}), the Discrete Cosine Transform (DCT)~\cite{1672377} projects trajectories into a compact frequency representation where a few coefficients encode the global motion pattern.

\begin{figure}[t]
    \centering
    \includegraphics[width=0.45\textwidth]{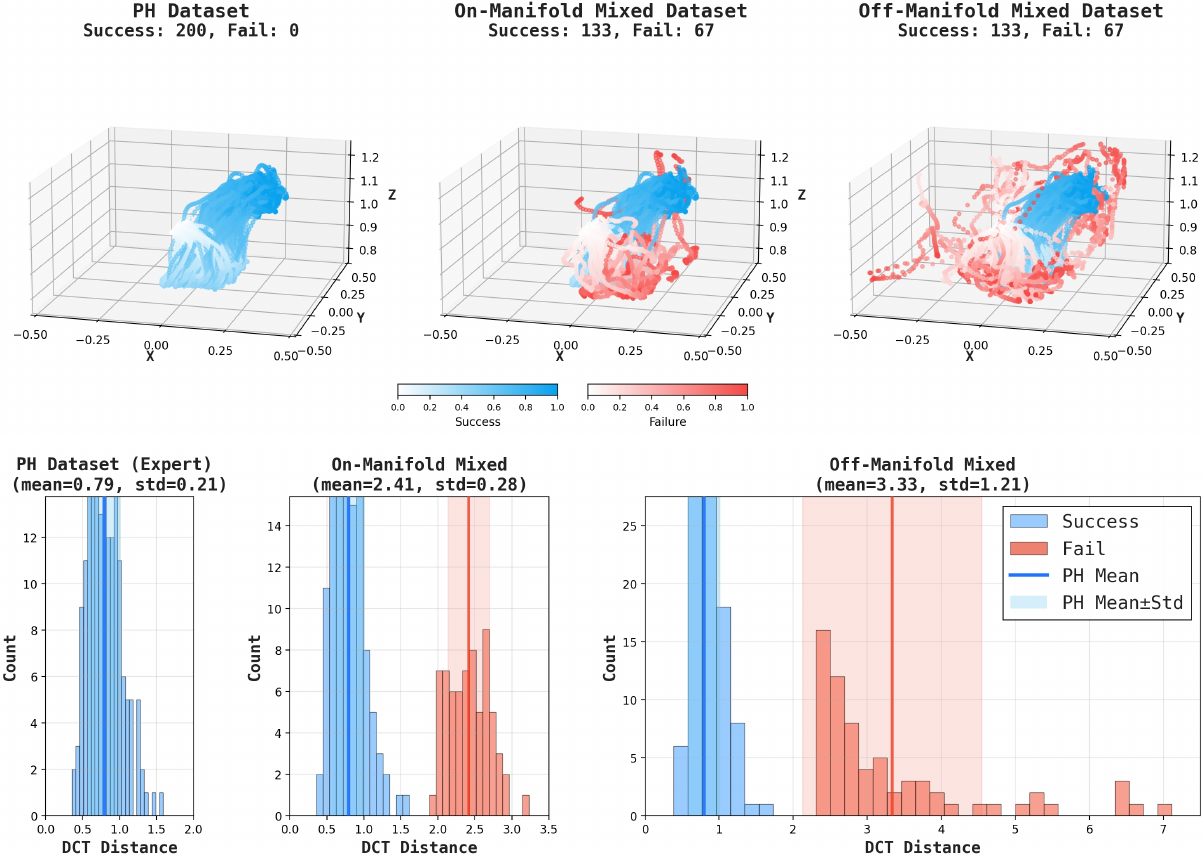}
    \caption{Spatial and spectral characteristics of trajectory types. Top: state-space visualization. Bottom: DCT frequency profiles. On-manifold failures preserve spectral structure similar to experts; off-manifold failures exhibit high-frequency irregularities. PH refers to Proficient Human Dataset.}
    \label{fig:empirical_dataset}
    \vspace{-1em}
\end{figure}

\begin{figure}[t]
    \centering
    \includegraphics[width=0.48\textwidth]{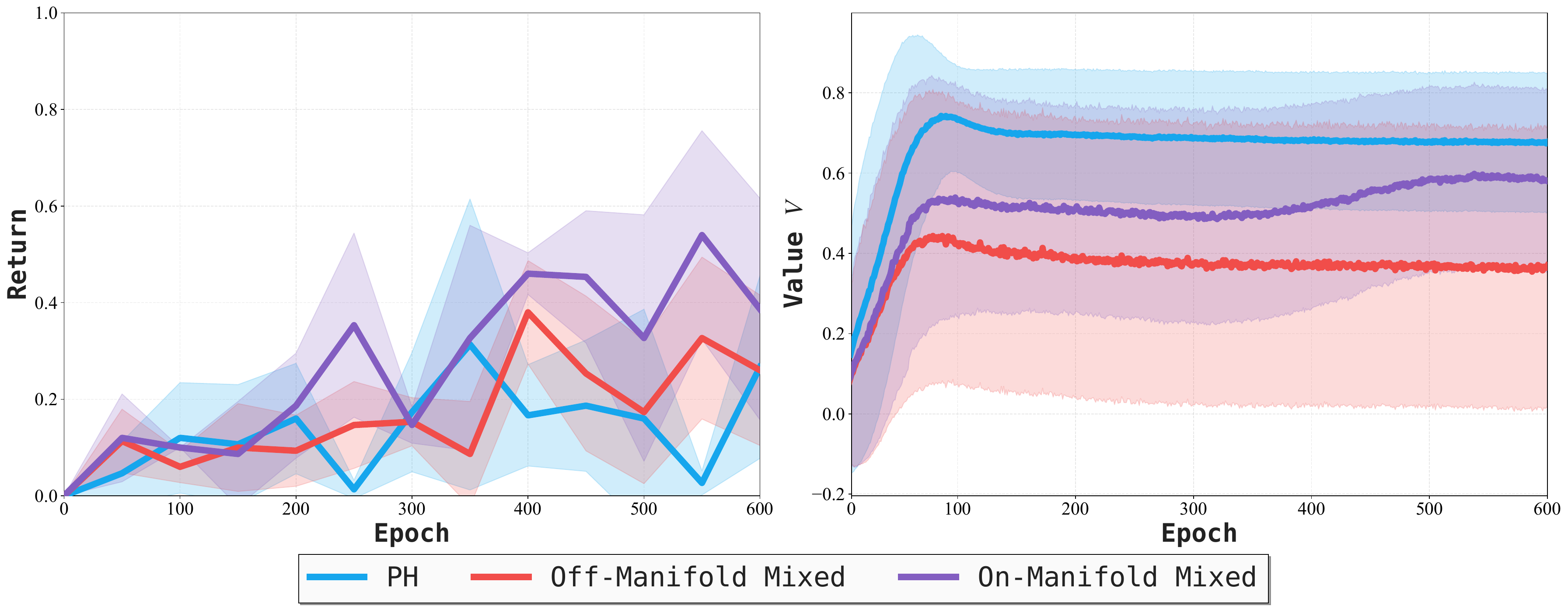}
    \caption{Offline RL (IQL) on datasets with different failure compositions. Left: policy return; on-manifold mixed data achieves the \rev{highest final converged performance}. Right: value estimates; on-manifold data produces calibrated estimates while off-manifold data induces excessive pessimism.}
    \label{fig:empirical_result_iql}
    \vspace{-1em}
\end{figure}

\textbf{Empirical Validation.}
We verify this spectral characterization on the \textbf{PickPlaceCan} task from RoboMimic~\cite{mandlekar2021matters}. Failures from an online RL agent (RLPD~\cite{ball2023efficient}) are classified as on-manifold (object contact achieved) or off-manifold (no meaningful contact) based on physical task progress.~\Cref{fig:empirical_dataset} confirms the spectral distinction: on-manifold failures share low-frequency profiles with expert data, while off-manifold failures exhibit irregular high-frequency content. To assess the impact on value learning, we train IQL~\cite{kostrikov2021offline} on datasets where 33\% of expert data is replaced by either failure type (\Cref{fig:empirical_result_iql}): on-manifold mixed data yields calibrated value estimates and the highest policy return, while off-manifold contamination induces excessive pessimism. These results motivate preserving on-manifold failures as calibration signals while suppressing off-manifold failures.

\subsection{Spectral Manifold Construction}
\label{sec:spectral_manifold}

REMA constructs $\cM_{\text{ref}}$ from successful demonstrations through geometric alignment and spectral compression.

\subsubsection{SE(3)-Aware Arc-Length Parameterization}

To decouple geometric structure from execution speed, we reparameterize trajectories by arc-length rather than elapsed time. For a trajectory $\tau = (\mathbf{x}_0, \mathbf{x}_1, \ldots, \mathbf{x}_T)$, the normalized arc-length at time $t$ is
\begin{equation}
    \xi_t = \frac{\sum_{j=1}^{t} w_j}{\sum_{j=1}^{T} w_j}, \quad w_t = \alpha_p \|\Delta\mathbf{p}_t\| + \alpha_\kappa \kappa_t + \alpha_r \theta_t + \alpha_g \|\Delta\mathbf{g}_t\|
    \label{eq:arc_length}
\end{equation}
where $\kappa_t = \arccos(\mathbf{v}_t \cdot \mathbf{v}_{t+1} / \|\mathbf{v}_t\|\|\mathbf{v}_{t+1}\|)$ captures translational curvature and $\theta_t = \|\text{Log}(\mathbf{q}_{t+1} \mathbf{q}_t^{-1})\|$ measures geodesic rotation on $\mathbb{S}^3$. The weighting coefficients $\alpha_p, \alpha_\kappa, \alpha_r, \alpha_g$ are set as the inverse of the 95th percentile of each quantity across all demonstrations, ensuring comparable scaling without task-specific tuning. \rev{Each trajectory is then resampled to $N$ uniform arc-length intervals by selecting the nearest executed point, so the resampled trajectory consists of physically executed states rather than synthesized intermediates. Quaternion sign consistency is enforced beforehand by flipping adjacent samples when $\mathbf{q}_t^\top \mathbf{q}_{t+1}<0$, resolving the $\mathbf{q}/-\mathbf{q}$ ambiguity before applying the DCT.} Since every trajectory is resampled along its own geometric progress $\xi \in [0,1]$ regardless of episode duration, early-terminated trajectories do not produce artificial edge discontinuities, and the high-frequency content of off-manifold failures (\Cref{fig:empirical_dataset}) reflects genuine spatial irregularity rather than transform artifacts.

\subsubsection{DCT Spectral Compression}

We transform aligned trajectories into the frequency domain via the Discrete Cosine Transform. For each dimension $d$ of the aligned trajectory $\hat{\tau}$, the DCT coefficients are:
\begin{equation}
    Z^{(d)}[k] = \sum_{n=0}^{N-1} \hat{\tau}^{(d)}[n] \cos\left[\frac{\pi}{N}\left(n + \frac{1}{2}\right)k\right]
    \label{eq:dct}
\end{equation}

The DCT is chosen for its energy compaction: smooth trajectories with bounded derivatives have rapidly decaying coefficients, so $K \ll N$ low-frequency components suffice to capture the essential motion structure. Unlike the DFT, the DCT yields a purely real representation without phase ambiguity. \rev{This spectral representation is closed-form and efficiently matching the constraints of real-time fine-tuning.}

We define the spectral embedding $\mathbf{z} = \text{DCT}(\hat{\tau})[:K, :] \in \mathbb{R}^{K \times D}$ and characterize $\mathcal{M}_{\text{ref}}$ by the empirical mean $\boldsymbol{\mu}_{\text{ref}}$ and standard deviation $\boldsymbol{\sigma}_{\text{ref}}$ across demonstration DCT coefficients.
\rev{The resulting distance corresponds to the within-subspace component of manifold proximity. The complementary projection error is the energy in truncated coefficients $n>K$; by the spectral decay result in the Appendix, this term decays as $O(K^{-(2k-1)})$ for $C^k$ trajectories and is small for smooth robotic motions. Moreover, high-frequency spatial anomalies typically alter arc length and the resampling grid, making them visible in the retained low-frequency coefficients rather than completely invisible to $d_{\text{spec}}$.}

\subsection{Credit Assignment with Reference Manifold}
\label{sec:calibration}

\textbf{Quality Evaluation.}
Given an online trajectory $\tau$, we quantify its alignment with the reference manifold through a normalized spectral distance, computed after the same arc-length parameterization and DCT described in~\Cref{sec:spectral_manifold}:
\begin{equation}
    d_{\text{spec}}(\tau) = \frac{1}{K \cdot D} \sum_{k=1}^{K} \sum_{d=1}^{D} \left| \frac{z_{\tau}^{(k,d)} - \mu_{\text{ref}}^{(k,d)}}{\sigma_{\text{ref}}^{(k,d)}+\rev{\eta}} \right|
    \label{eq:spectral_distance}
\end{equation}

Normalizing by $\boldsymbol{\sigma}_{\text{ref}}$ ensures scale invariance: low-variance coefficients encoding consistent task structure contribute more discriminatively, while high-variance coefficients are down-weighted. A trajectory is classified by
\begin{equation}
\begin{split}
    \text{OnManifold}(\tau) &= \mathbf{1}[d_{\text{spec}}(\tau) < \theta], \\
    \theta &= \alpha \cdot Q_{95}(\{d_{\text{spec}}(\tau_i)\}_{\tau_i \in \mathcal{D}})
    \label{eq:threshold}
\end{split}
\end{equation}

where $Q_{95}$ denotes the 95th percentile of spectral distances among demonstrations and $\alpha > 1$ (detailed analysis in Appendix) allows valid behavioral variations beyond the success-only distribution. Using a high quantile rather than the maximum prevents threshold inflation by outliers.

\textbf{Reward Calibration.}
\rev{Here, we refer to calibration as post-processing the rewards stored in the replay buffer according to the trajectory's manifold alignment, without changing the task success condition or the base RL objective.}
Let $r_t^{\text{env}}$ denote the original environment reward ($+1$ at terminal success, $0$ otherwise). Upon episode termination, REMA assigns calibrated rewards:
\begin{equation}
    \tilde{r}_t = \begin{cases}
        r_t^{\text{env}} & \text{if success} \\
        0 & \text{if failure} \land \text{OnManifold}(\tau) \\
        -\epsilon & \text{if failure} \land \neg\text{OnManifold}(\tau)
    \end{cases}
    \label{eq:calibration}
\end{equation}

The asymmetric design penalizes off-manifold failures rather than rewarding on-manifold ones, avoiding dense positive rewards that risk reward hacking~\cite{skalse2022defining}. For a horizon-$H$ off-manifold trajectory, the cumulative penalty $\epsilon(1-\gamma^H)/(1-\gamma) \approx \epsilon H$ enables small per-step values to compound into substantial value differentiation via Bellman backups.

A natural concern is whether this suppresses novel strategies. Three elements mitigate this: (1) successful trajectories receive full reward regardless of spectral distance (\Cref{eq:calibration}, case 1), so novel strategies are reinforced immediately upon success; (2) the small $\epsilon$ yields cumulative penalties modest relative to the discounted success return; (3) the EMA update (\Cref{eq:ema_update}) expands the manifold boundary as novel successes emerge. In the HIL setting, occasional intervention further accelerates this adaptation.

\textbf{Manifold Adaptation.}
When online successes accumulate beyond a threshold (\eg, 10), the spectral statistics are updated via exponential moving average:
\begin{equation}
\label{eq:ema_update}
\begin{split}
    \boldsymbol{\mu}_{\text{ref}} & \leftarrow (1 - \beta) \boldsymbol{\mu}_{\text{ref}} + \beta \boldsymbol{\mu}_{\text{new}}, \\
    \boldsymbol{\sigma}_{\text{ref}} & \leftarrow (1 - \beta) \boldsymbol{\sigma}_{\text{ref}} + \beta \boldsymbol{\sigma}_{\text{new}}
\end{split}
\end{equation}
where $\beta = 0.4$ favors adaptation to online behavior, enabling discovery of motion patterns beyond initial demonstrations.

\section{Theoretical Analysis}
\label{sec:theory}

We provide theoretical justification for REMA's reward calibration. The penalties restrict the effective value function class to manifold-aligned functions and reduce the concentrability coefficient governing sample complexity (proofs in Appendix); here we focus on how calibration reshapes the value landscape.

Step-level calibration modifies the Bellman backup $Q(s_t, a_t) \leftarrow \tilde{r}_t + \gamma \max_{a'} Q(s_{t+1}, a')$. For off-manifold trajectories, every transition contributes $\tilde{r}_t = -\epsilon$, systematically lowering Q-values along such rollouts.

\begin{proposition}[Value Suppression]
\label{prop:value_suppression}
Let $Q^{\text{sparse}}$ and $Q^{\text{REMA}}$ denote the Bellman fixed points under sparse reward and REMA calibration. \rev{For any $(s,a)$, let $p_{\text{off}}(s,a)$ be the probability of an off-manifold continuation and $\bar{G}_{s,a}=\mathbb{E}[(1-\gamma^H)/(1-\gamma)\mid s,a,\mathrm{off}]$ be its expected discounted horizon. Then}
\begin{equation}
    \rev{Q^{\text{REMA}}(s,a)=Q^{\text{sparse}}(s,a)-p_{\text{off}}(s,a)\epsilon \bar{G}_{s,a}.}
\end{equation}
\end{proposition}

\rev{The suppression combines off-manifold likelihood, penalty magnitude, and effective discounted horizon, explaining REMA's ability to lower values for early-stage divergent behaviors.} This local effect aggregates into a global gap:

\begin{proposition}[Q-Value Gap Expansion]
\label{prop:gap_expansion}
Let $\mathcal{S}_{\text{on}}$ and $\mathcal{S}_{\text{off}}$ partition state regions by predominant trajectory type. \rev{Define}
\[
\rev{
    \Delta_{\text{off}}^{G}
    =
    \mathbb{E}_{s\in \mathcal{S}_{\text{off}}}[p_{\text{off}}(s,a)\bar{G}_{s,a}]
    -
    \mathbb{E}_{s\in \mathcal{S}_{\text{on}}}[p_{\text{off}}(s,a)\bar{G}_{s,a}].
}
\]
\rev{Then the Q-value gap satisfies}
\begin{equation}
\begin{split}
    & \rev{\mathbb{E}_{s \in \mathcal{S}_{\text{on}}}[Q^{\text{REMA}}(s,a)] - \mathbb{E}_{s \in \mathcal{S}_{\text{off}}}[Q^{\text{REMA}}(s,a)]} \\
    & \rev{= \Delta Q^{\text{sparse}}+\epsilon\Delta_{\text{off}}^{G}.}
\end{split}
\end{equation}
\rev{Thus REMA expands the gap whenever off-manifold regions have a larger weighted probability of off-manifold continuation, \ie, $\Delta_{\text{off}}^{G}>0$. For comparable-horizon episodes, this reduces to the intuitive horizon-amplified separation.}
\end{proposition}

\begin{figure*}[t]
    \centering
    \includegraphics[width=\textwidth]{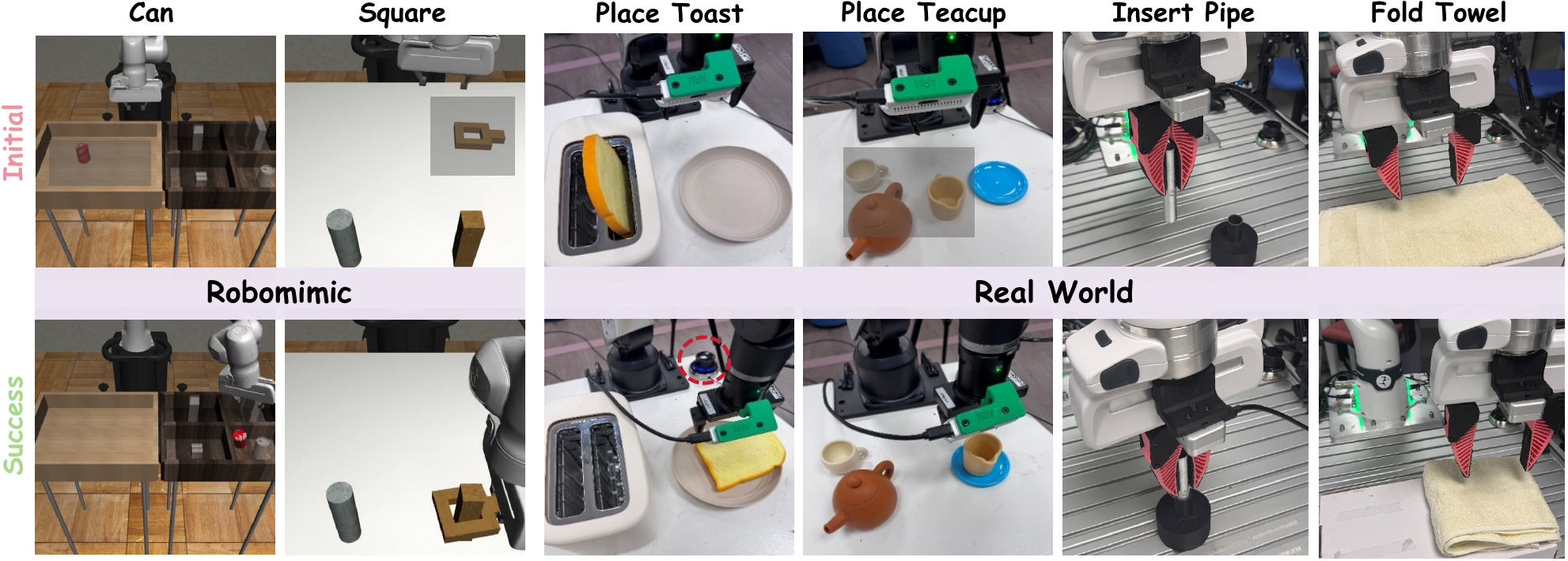}
    \caption{Task illustrations. The top row shows the initial setup and position variation (shaded area); the bottom row shows the successful end states. All tasks use a sparse reward of 1 for success and 0 otherwise.}
    \label{fig:task_setup}
    \vspace{-0.4cm}
\end{figure*}

This gap expansion amplifies value differentiation beyond what sparse rewards provide, consistent with the connection between linear reward shifting and pessimistic value initialization~\cite{sun2022optimistic}. We verify this empirically in~\Cref{sec:behavior}. However, reward shaping must not alter the optimal policy:

\begin{theorem}[Policy Invariance]
\label{thm:policy_invariance}
Let $\pi^*$ achieve success probability $p^*$ with expected horizon $H$ under sparse reward. If all successful trajectories are classified as on-manifold, then $\pi^*$ remains optimal under REMA whenever
\begin{equation}
    \epsilon < \frac{(p^* - p_{\max})(1-\gamma)}{(1-p^*)(1 - \gamma^H)}
    \label{eq:epsilon_bound}
\end{equation}
where $p_{\max}$ is the highest success probability among suboptimal policies.
\end{theorem}

The bound requires $\epsilon$ to be small relative to the optimality gap, consistent with our ablation (\Cref{sec:ablation}) where $\epsilon = 0.01$ is optimal. \rev{The on-manifold classification of all successes is a sufficient condition for the intuition; in practice, success-invariant rewards and EMA adaptation reduce the impact of occasional successful outliers.}

\section{Experiments}
\label{sec:experiments}

We evaluate REMA on robotic manipulation tasks in simulation and real-world settings, addressing: (1) sample efficiency and learning stability, (2) online fine-tuning of pretrained policies, (3) analysis of REMA's behavior, and (4) robustness to key design choices. We also clarify the limitation and discuss the boundary of REMA with a failure study.

\begin{figure}[t]
    \centering
    \includegraphics[width=0.98\columnwidth]{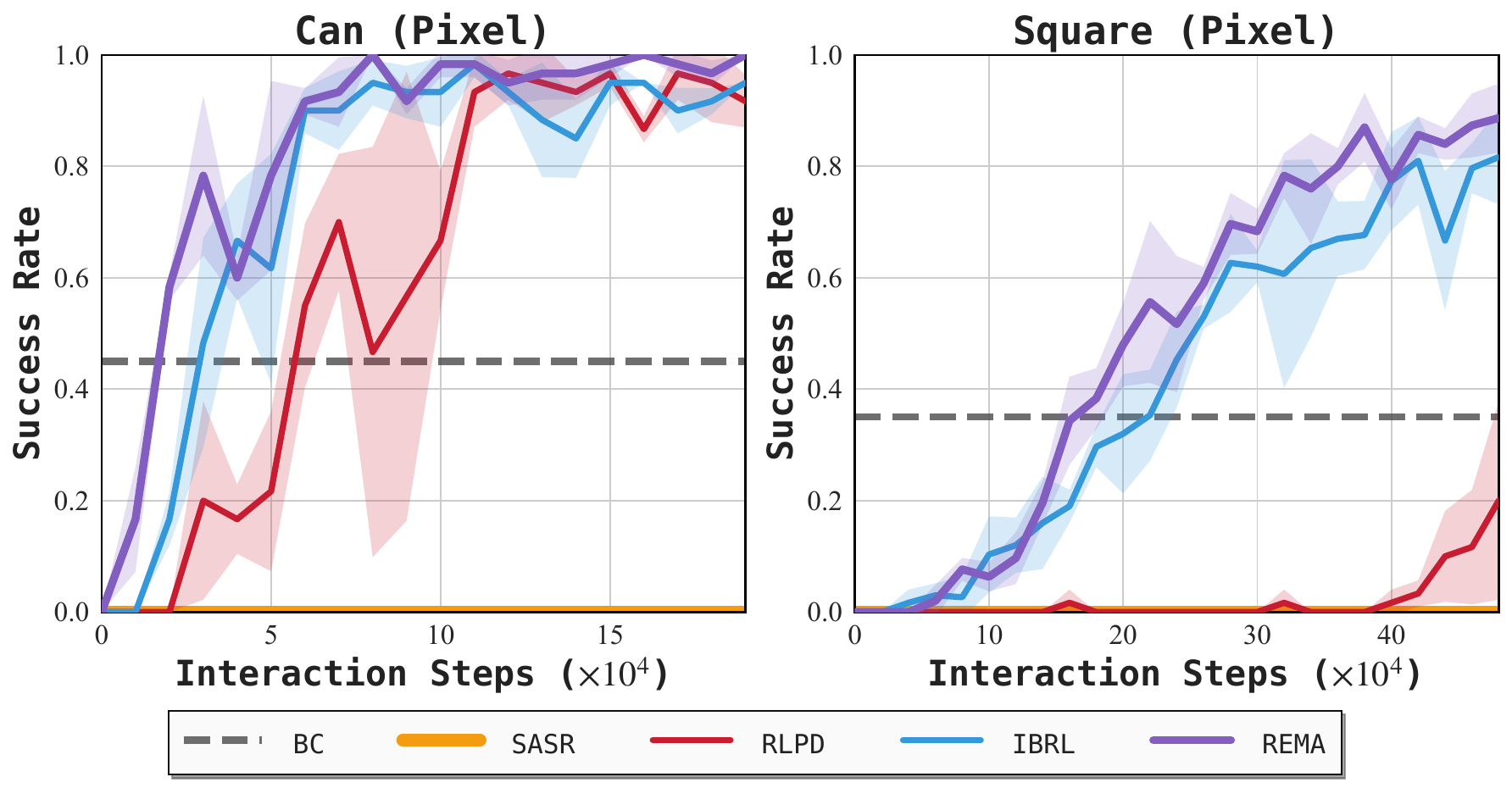}
    \caption{Results on RoboMimic. REMA outperforms baselines on both Can and Square tasks.}
    \label{fig:scratch_robomimic}
\vspace{-2em}
\end{figure}

\subsection{Experimental Setup}
\label{sec:setup}

\textbf{Simulation.} We use RoboMimic~\cite{mandlekar2021matters} benchmark tasks: \textbf{Can} (pick and place) and \textbf{Square} (precise nut assembly), following previous works~\cite{hu2023imitation, ren2024diffusion}. We compare against BC (behavior cloning), IBRL~\cite{hu2023imitation}, RLPD~\cite{ball2023efficient}, and SASR~\cite{ma2024highly}. All methods use identical seeds and hyperparameters following the original papers. Results report mean and standard deviation over 3 runs.

\textbf{Real World.} \rev{We evaluate on both the Galaxea-A1 (A1) and Franka Research~3 (FR3) platforms, each with side-fixed and wrist-mounted cameras and a 6D SpaceMouse for human intervention.} We compare against HIL-SERL~\cite{luo2025precise} (human-in-the-loop RL using RLPD) for scratch training, and WSRL~\cite{zhou2024efficient} (warm-start fine-tuning with high initial UTD) for offline-to-online transfer. \rev{All experiments follow the human-in-the-loop paradigm, where intervention provides corrective data for difficult real-world exploration~\cite{luo2025precise,zhou2024efficient}.}
\rev{For each scratch-training comparison, REMA and HIL-SERL use the same offline data and intervention equipment; REMA differs only by applying manifold-based reward calibration to the collected trajectories. Place Toast and Place Teacup on A1 are reported from a single training run, with each policy evaluated by 20 autonomous trials. Insert Pipe and Fold Towel on FR3 are reported as mean and standard deviation across three independent training runs, with each run evaluated by 20 autonomous trials.}

\begin{figure*}[t]
    \centering
    \includegraphics[width=\textwidth]{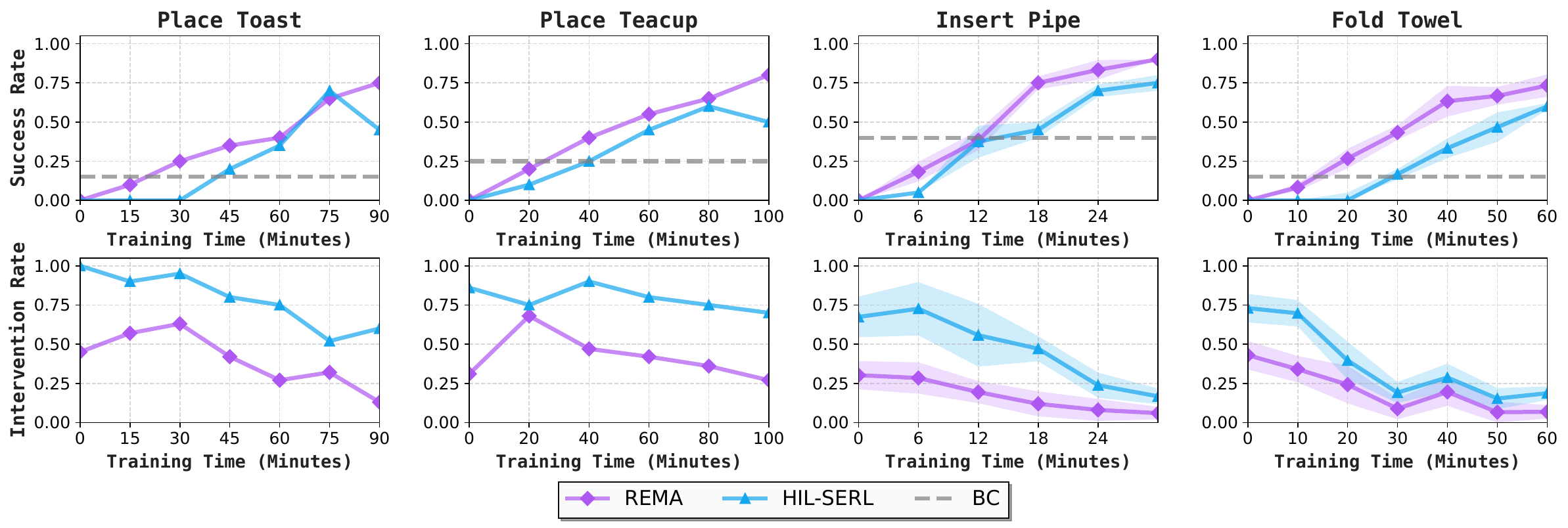}
    \caption{\rev{Real-world scratch-training results. REMA outperforms HIL-SERL and reduces human effort under the same wall-clock budget. Place Toast and Place Teacup on A1 are single-run results evaluated with 20 autonomous trials; Insert Pipe and Fold Towel on Franka Research~3 are evaluated across three independent training runs, with shaded bands reporting training variance.}}   
    \label{fig:scratch_realworld}
\end{figure*}

We design \rev{four} real-world tasks evaluating precision, stability, and \rev{contact sensitivity}:
\textbf{Place Toast} (A1) requires picking toast from the toaster and placing it on a plate.
\textbf{Place Teacup} (A1) requires grasping a target teacup among distractors
and placing it on a plate.
\rev{\textbf{Insert Pipe} (FR3) requires tight-tolerance contact insertion.
\textbf{Fold Towel} (FR3) requires manipulating a deformable towel.}
Object initialization regions are shown in~\Cref{fig:task_setup} (shaded areas). We collect 20 expert demonstrations before online training, with the same data used in RLPD. The evaluation consists of 20 consecutive autonomous trials. \rev{We judge success manually to avoid pretrained classifier error.} Detailed protocols are provided in the Appendix.

\subsection{Sample Efficiency and Learning Stability}
\label{sec:performance}

Results are presented in~\Cref{fig:scratch_robomimic} and~\Cref{fig:scratch_realworld}. In simulation, REMA achieves superior performance in both early-stage learning and final convergence, with lower variance across runs. SASR suffers from reward hacking and fails to improve consistently (see Appendix for analysis).

In real-world experiments, REMA achieves monotonic improvements across all tasks, whereas HIL-SERL degrades after extended training. \rev{Under the same wall-clock training budget, REMA lowers the intervention rate from 60.8\% to 29.9\% and increases autonomous success from 62.5\% to 80.6\%.} \rev{This improvement is observed on both the single-run A1 tasks and the three-run FR3 tasks, with low cross-run variance on FR3 (shaded bands in~\Cref{fig:scratch_realworld}).} The improvement stems from REMA's ability to turn early off-manifold failures into negative value-learning evidence once informative trajectories emerge through human intervention.

\begin{table}[t]
    \centering
    \caption{Real-world policy fine-tuning results. REMA improves upon offline pretraining and outperforms WSRL under the same time budget. \rev{Place Teacup on A1 is reported from a single online fine-tuning run; Insert Pipe and Fold Towel on FR3 report mean $\pm$ std over three independent online fine-tuning runs.}}
    \label{tab:wsrl_realworld} 
    \renewcommand{\arraystretch}{1.3} 
    \begin{tabular*}{\columnwidth}{l|@{\extracolsep{\fill}}ccc}
        \toprule
        \textbf{Task} & \textit{Pretrained}  & \textit{WSRL} & \textit{REMA} \\
                      & Cal-QL & @ 30 min      & @ 30 min   \\
        \midrule
        Place Teacup & 9/20 & 13/20 &  \textbf{16/20} \\
        \midrule
        \rev{Insert Pipe} & \rev{11/20} & \rev{17($\pm 2$)/20} &  \rev{\textbf{19($\pm 1$)/20}} \\
        \midrule
        \rev{Fold Towel} & \rev{6/20} & \rev{11($\pm 3$)/20} &  \rev{\textbf{14($\pm 2$)/20}} \\
        \bottomrule
    \end{tabular*}
\end{table}

\subsection{Online Fine-tuning of Pretrained Policies}
\label{sec:finetune}

Beyond learning from scratch, REMA also calibrates offline-to-online fine-tuning. We compare against WSRL~\cite{zhou2024efficient} and apply REMA during both online collection and replay-buffer updates. Results are shown in~\Cref{tab:wsrl_realworld}. \rev{Under a matched 30-minute online budget, REMA consistently outperforms WSRL across all three real-world tasks, with the largest cross-run gain on the deformable Fold Towel task.} The gain arises because REMA's calibration suppresses off-manifold deviations at out-of-distribution states, stabilizing the fine-tuning process.

\begin{figure}[t]
    \centering
    \includegraphics[width=0.98\columnwidth]{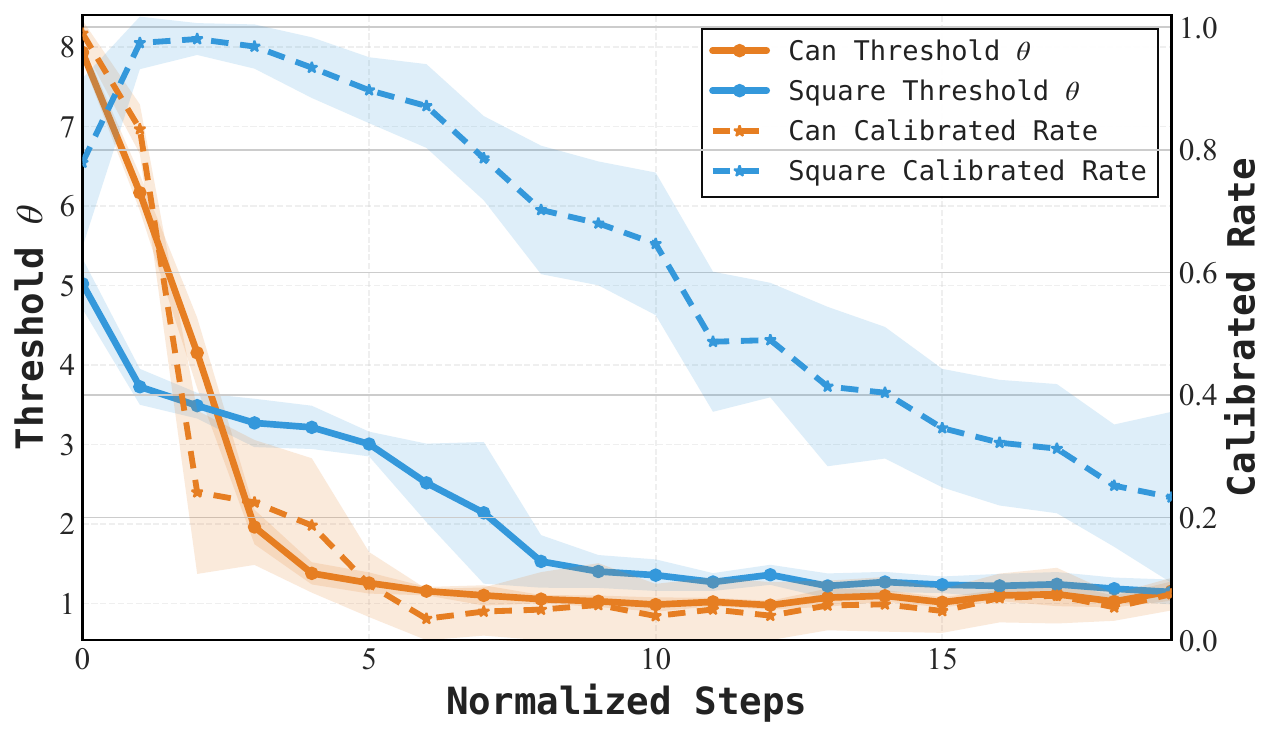}
    \caption{Learning dynamics on RoboMimic. The threshold $\theta$ (left) and \rev{calibration rate} (right) during training; the declining \rev{calibration rate} shows that REMA's penalty is self-regulating.}
    \label{fig:theta_analysis}
\end{figure}

\subsection{Understanding REMA's Behavior}
\label{sec:behavior}

To understand how manifold calibration interacts with policy optimization, we examine two diagnostic signals: the calibration dynamics during training and the spatial structure of the learned value distribution.

\textbf{Calibration Dynamics.}
\Cref{fig:theta_analysis} shows that the threshold $\theta$ (solid line) decreases across training for both tasks, reflecting manifold adaptation as online successes are incorporated via the EMA update. More revealing is the \rev{calibration rate} (dotted line), defined as the fraction of failed trajectories classified as off-manifold per evaluation cycle. In early training, the policy produces predominantly erratic rollouts, resulting in calibration rates near 1.0. As learning progresses and the policy aligns with the manifold, this rate drops substantially, falling below 0.05 on Can. This confirms that REMA's penalty is self-regulating: strong suppression when the policy explores randomly, relaxed constraints as it matures. The slight late-training increase on Can suggests that continued penalization of off-manifold deviations helps maintain the value function's sharpness, which partly explains REMA's ability to surpass the baseline plateau.

\begin{figure}[t]
    \centering
    \includegraphics[width=0.98\columnwidth]{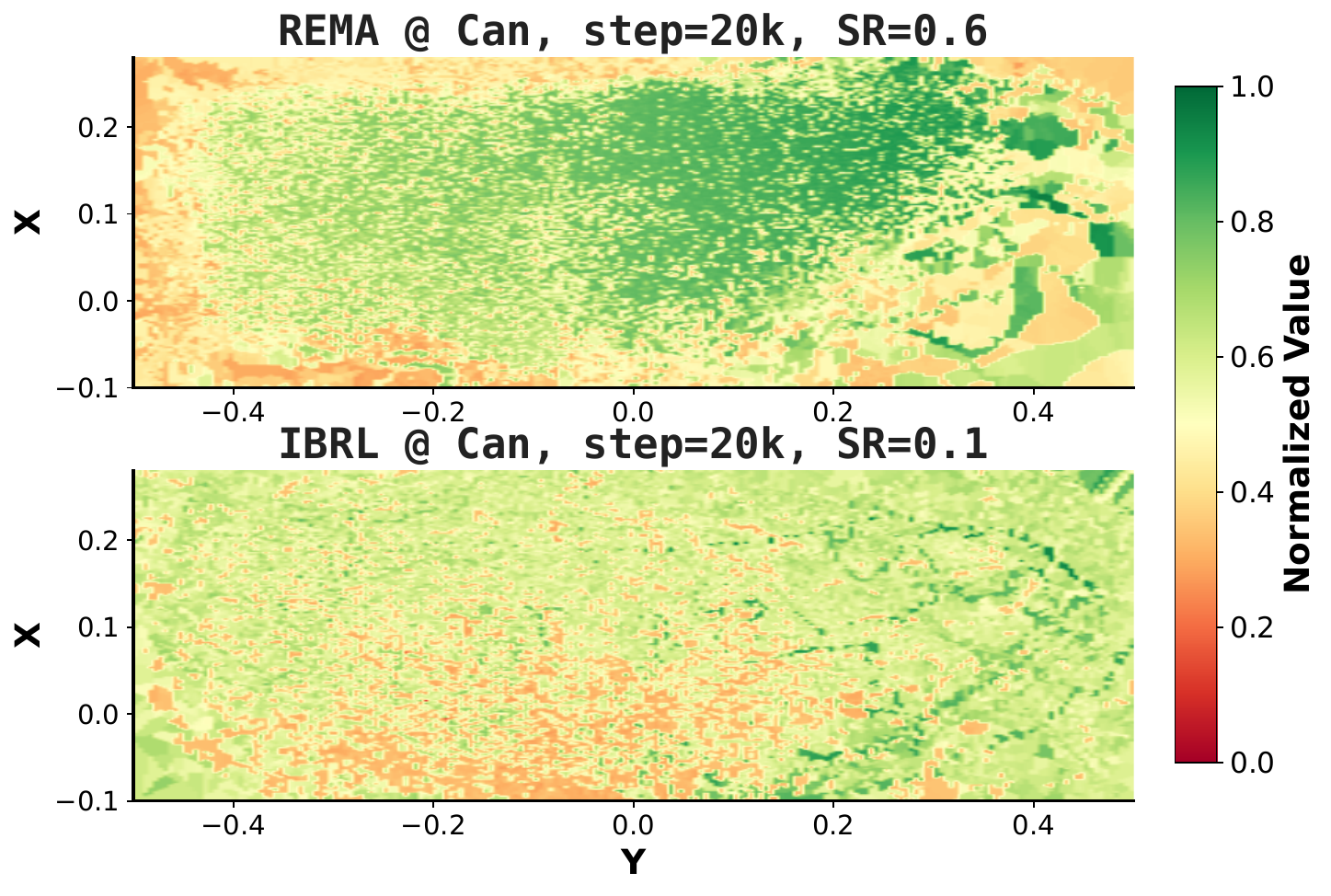}
    \caption{Value learning comparison. \rev{We refer to SR as Success Rate.} The normalized Q-value landscape over end-effector positions at 20k steps; REMA exhibits sharp value boundaries while IBRL lacks spatial differentiation.}
    \label{fig:q_analysis}
\end{figure}

\textbf{Value Landscape.}
\Cref{fig:q_analysis} visualizes the normalized Q-value landscape over end-effector positions for REMA and IBRL at 20k training steps on Can. REMA produces a value function with pronounced spatial differentiation: task-relevant regions exhibit concentrated high values, while out-of-distribution areas are clearly suppressed, forming sharp value boundaries. IBRL's landscape is diffuse. This contrast validates the gap expansion predicted by Proposition~\ref{prop:gap_expansion} and suggests that manifold-calibrated penalties induce more sensitivity to geometric task structure.

\subsection{Robustness Analysis}
\label{sec:ablation}

We conduct ablation studies on two key design choices below;  \rev{additional analysis on demonstration quantity and quality, adaptive penalties, and DCT cutoff $K$ are provided in the Appendix.}

\textbf{Penalty Magnitude.} As shown in~\Cref{fig:ablation} (left), $\epsilon = 0.01$ yields optimal performance, whereas large penalties lead to premature value collapse, consistent with the bound in Theorem~\ref{thm:policy_invariance}. Positive bonuses for on-manifold trajectories lead to reward hacking.

\begin{figure}[t]
    \centering
    \includegraphics[width=0.98\columnwidth]{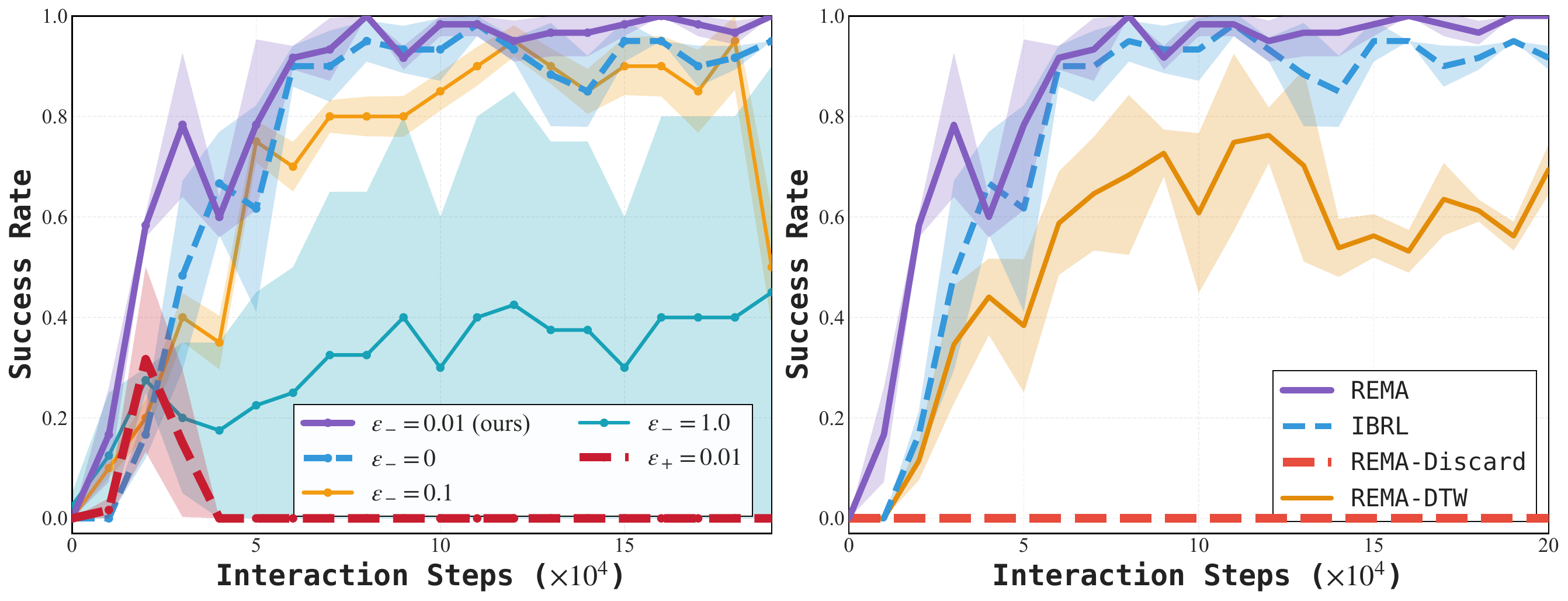}
    \caption{Ablation studies on RoboMimic. Left: effect of penalty magnitude $\epsilon$; small values yield optimal performance as predicted by Theorem~\ref{thm:policy_invariance}. Right: comparison of distance metrics; DCT outperforms temporal alignment (DTW).}
    \label{fig:ablation}
\end{figure}

\textbf{Distance Metric.} We compare spectral distance against Dynamic Time Warping (DTW)~\cite{berndt1994using} for temporal alignment.~\Cref{fig:ablation} (right) shows that DTW fails to improve learning, as it requires task-specific hyperparameter engineering when trajectory distributions vary significantly. Directly discarding off-manifold trajectories yields a 0\% success rate, as it exacerbates the sparse-reward problem.

\begin{figure}[t]
    \centering
    \includegraphics[width=0.98\columnwidth]{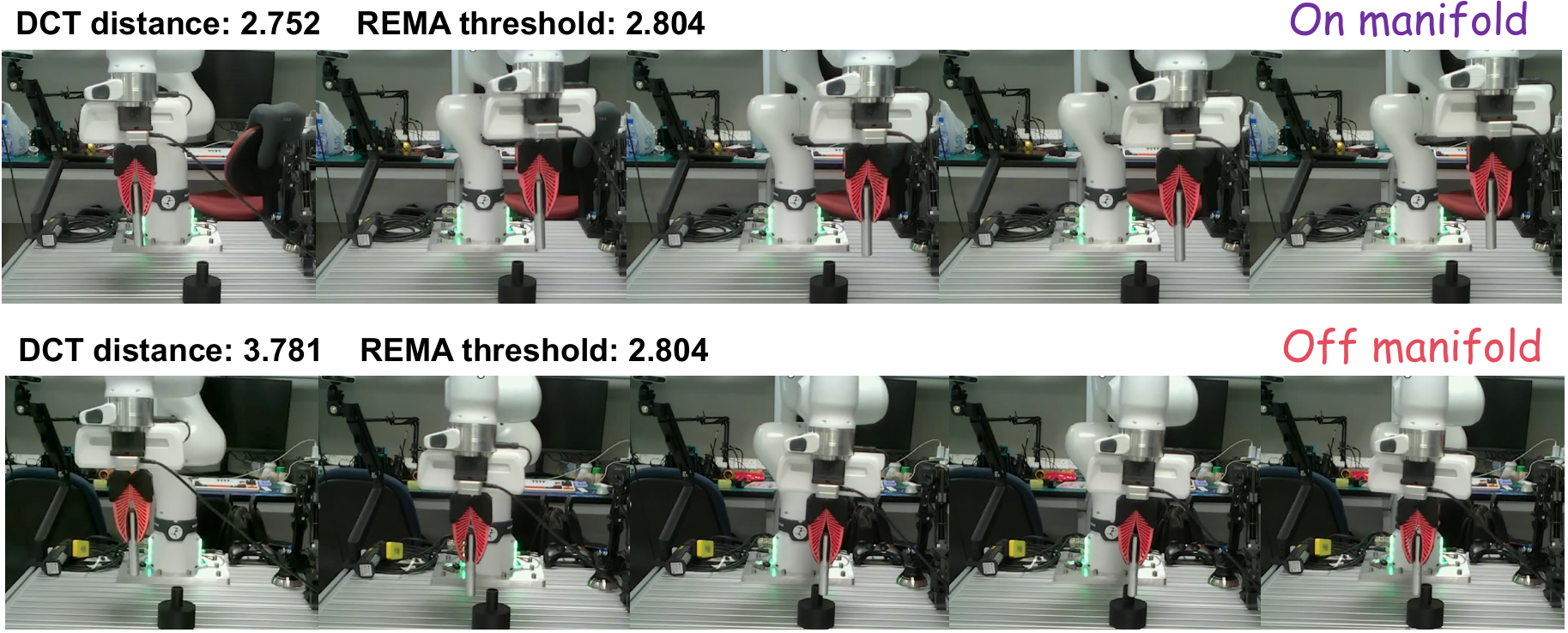}
    \caption{\rev{Illustrative misclassifications of $d_{\text{spec}}$ on Fold Towel. Top: a spatially distant rollout judged on-manifold because its retained low-frequency profile resembles successful behavior. Bottom: a near-success rollout judged off-manifold due to local hesitation and shaking.}}
    \label{fig:failure_mode}
\end{figure}

\rev{\subsection{Failure Mode Analysis}
\label{sec:failure_analysis}
 To characterize where the classifier helps and where it errs, we examined the misclassifications of $d_{\text{spec}}$ on the FR3 Fold Towel task (\Cref{fig:failure_mode}). The top row shows a divergent rollout that remains within the threshold because its retained low-frequency profile resembles successful behavior despite being spatially far from the reference. The bottom row shows a near-success rollout judged off-manifold because local hesitation and shaking inflate low-frequency variation. These cases delineate the working regime of $d_{\text{spec}}$: it captures global motion shape---which is precisely what enables robustness to execution-speed variability---but is less sensitive to spatial outcome or to localized irregularities. Representative extensions addressing these regimes are discussed in~\Cref{sec:conclusion}. 
 
 We further analyze multimodal behavior under online RL in the Appendix.}

\section{Conclusion}
\label{sec:conclusion}
We introduce REMA, a framework that resolves a critical inefficiency in sparse-reward manipulation: the ambiguity between informative near-misses and irrelevant divergent failures. By leveraging the spectral geometry of successful behaviors, REMA transforms ambiguous failure signals into a discriminative guide for value learning, requiring no auxiliary networks or modifications to the underlying RL algorithm. Our theoretical analysis suggests that this alignment can reduce effective sample complexity by constraining the value function class under the stated assumptions. \rev{Empirically, REMA improves sample efficiency on the evaluated simulation and real-world tasks, lowering intervention by over 50\% and increasing success performance from 62.5\% to 80.6\% in human-in-the-loop deployment.}

Several directions remain open. The single-Gaussian manifold ($\boldsymbol{\mu}_{\text{ref}}, \boldsymbol{\sigma}_{\text{ref}}$) assumes a uni-modal success distribution; for tasks with qualitatively distinct modes, per-cluster statistics or a Gaussian mixture can maintain separate boundaries. Although small $\epsilon$, success-invariant rewards, and EMA updates protect novel successful strategies, REMA still favors known motion structures and may slow the discovery of fundamentally different solutions. REMA also focuses on task-space end-effector trajectories, suiting quasi-static manipulation where geometry dominates; timing-sensitive or safety-critical tasks may require time-aware or augmented representations, and REMA composes naturally with joint-space safety filters that constrain the action set. DCT may underweight localized contact events, as seen in the failure analysis; multi-resolution or learned manifolds are natural next steps, particularly when extended online-adaptation budgets justify the additional representation-training cost.

\bibliographystyle{IEEEtran}
\bibliography{reference}

\end{document}